\documentclass[11pt]{article}
\usepackage[margin=1in]{geometry}
\usepackage[T1]{fontenc}
\usepackage{lmodern}
\usepackage{microtype}
\usepackage{graphicx}
\usepackage{booktabs}
\usepackage{multirow}
\usepackage{amsmath}
\usepackage{xcolor}
\usepackage{placeins}
\usepackage[hidelinks]{hyperref}
\usepackage{caption}
\newcommand{\vh}{\textsc{vla-hip}}

\title{\vh: Real-Time Vision-Language-Action Inference on an AMD APU\\
with HIP Kernels and Reference-Gated Numerics}
\author{Alex He\qquad Andy Luo\\\small Advanced Micro Devices, Inc. (AMD)\\\small \texttt{alehe@amd.com} (\href{https://github.com/alexhegit}{github.com/alexhegit})\quad\texttt{andy.luo@amd.com}}
\date{December 2026}

\begin{document}
\maketitle

\begin{abstract}
Vision-language-action (VLA) policies are deployed on small computers next to
the robot, where their inference latency sets the control rate. Optimized VLA
inference is mature on NVIDIA GPUs and on CPUs. On an AMD Ryzen AI Max+ 395,
a recent benchmark finds no fused kernels or low-bit paths for VLAs, and
FlashRT's newer RDNA backend runs three policies in BF16. We present
\vh{}, a single HIP inference engine that runs eleven open policies on the
Radeon 8060S integrated GPU of that chip (gfx1151): SmolVLA, $\pi_{0.5}$,
GR00T N1.7, VLA-JEPA, TurboVLA, VLA-Adapter, Xiaomi-Robotics-0 and -1,
LingBot-VLA-V2, X-VLA, and the world-action model LingBot-VA. Every model is
gated numerically against an independent CPU reference (action cosine
$\geq 0.9999$ for the models with a C++ reference), every release is checked
bit for bit against the previous one, and every model runs in a simulated
closed loop, where its task success matches the reference engine's. \vh{} is
7.9 to 22.7$\times$ faster than the CPU reference engines, 2.4 to 8.1$\times$
faster than vla.cpp's own ROCm backend, 1.7 to 3.7$\times$ faster than the
best PyTorch configuration on the same GPU, and uses 3 to 13$\times$ less
energy per inference than vla.cpp's engines. In a GEAR-SONIC whole-body stack on a
simulated Unitree G1, the same GR00T N1.7 checkpoint runs at half the
observation-to-action latency of a PyTorch ROCm path on this chip
($\approx$65\,ms against 123\,ms at 5\,Hz), holds that margin for thirty
minutes, and leaves the 1\,kHz bus and 50\,Hz decoder their own cores. An ablation shows that the gain comes from GEMM and
attention kernels shaped for the few-row matrices of a VLA call, not from
launch overhead: graph capture changes latency by at most 2\%. The code, the
gates and every measurement script are open source.
\end{abstract}

\section{Introduction}

A VLA policy maps camera images, a language instruction and the robot state
to a chunk of future actions. Most current policies share one structure: a
vision-language backbone encodes a prefix once, and an action head generates
the chunk, often in several flow-matching or diffusion steps over a few dozen
action tokens~\cite{black2025pi0,black2025pi05,bjorck2025gr00t,shukor2025smolvla}.
On the robot, the time of one such call bounds how often the policy can
replan, and slow calls force long open-loop action chunks.

Deployment-oriented runtimes exist for some of these models. TensorRT~\cite{tensorrt}
targets NVIDIA GPUs; FlashRT~\cite{su2026flashrt} targets them first and has
ROCm backends for CDNA and RDNA GPUs; vla.cpp~\cite{nguyen2026vlacpp}
and Embodied.cpp~\cite{xu2026embodiedcpp} are portable C++ runtimes built on
ggml~\cite{ggml}. On AMD's Strix Halo APU, a 40-CU RDNA~3.5 GPU sharing LPDDR5X
memory with sixteen Zen~5 cores in one package, the situation is different:
VLA-HWBench~\cite{xu2026vlahwbench} measures eighteen VLAs on this chip
through PyTorch and
finds that ``only compilation exists there'', that optimization widens the gap
to an NVIDIA Jetson AGX Thor from 2.0--2.5$\times$ to 5.7--7.8$\times$, and
that the vision stage runs largely without the matrix units.

The chip matters beyond the desktop. AMD's Ryzen AI Embedded X100 series
brings the same combination of Zen~5 cores, an RDNA~3.5 GPU and an NPU on one
SoC to robots and other physical-AI systems, and AMD characterizes the
series' top part, the X199, on a Ryzen AI Max+ 395 configured to the X199's
clocks and power limits~\cite{amdx100}. Results on this chip therefore speak
directly to that robotics platform.

This report describes \vh{}~\cite{vlahipc}, an inference engine written directly in HIP~\cite{rocm} for
this GPU (gfx1151), and what it achieves. Its contributions are:
\begin{enumerate}
\item \textbf{One engine, eleven models.} Ten VLA policies behind one C API,
  covering flow-matching action experts with joint attention over the
  backbone's KV ($\pi_{0.5}$, SmolVLA, LingBot-VLA-V2 with a 32-expert MoE),
  DiTs that cross-attend to backbone layers (GR00T N1.7, VLA-JEPA,
  Xiaomi-Robotics-0/1, X-VLA), and one-pass decoders (TurboVLA, VLA-Adapter),
  plus a world-action model (LingBot-VA) with video diffusion on its own
  graph family (\S\ref{sec:engine}).
\item \textbf{Reference-gated numerics for robot-critical inference.} Each
  model has a numeric gate against an independent reference, graph and eager
  execution agree bit for bit, each release is compared bit for bit with the
  last over 228 outputs, and a noise-floor test compares engine differences
  with the spread of the policy's own sampling noise (\S\ref{sec:correctness}).
\item \textbf{Measurements on one APU.} Latency against CPU engines, vla.cpp's
  ROCm backend and PyTorch with \texttt{torch.compile} on the same GPU; an
  ablation of the optimizations; energy per inference; and rooflines
  (\S\ref{sec:eval}).
\item \textbf{Closed-loop evidence.} LIBERO~\cite{liu2023libero} for eight
  VLAs on all four suites and for LingBot-VA on LIBERO-10, RoboCasa for
  Xiaomi-Robotics-1, RoboTwin~2.0 for LingBot-VLA-V2, and LIBERO against the
  wall clock, where the faster engine reaches the goal sooner
  (\S\ref{sec:closedloop}).
\item \textbf{A whole-body system case study.} GR00T N1.7 driving NVIDIA's
  GEAR-SONIC~\cite{luo2026sonic} controller on a simulated Unitree G1, next
  to a PyTorch ROCm path on the same APU: deployment architecture, latency
  under the full bus/decoder load, thirty-minute stability, core
  partitioning and open-loop token accuracy (\S\ref{sec:sonic}).
\end{enumerate}

\section{Background and related work}

\paragraph{VLA policies and their action generators.} OpenVLA-style models
decode actions token by token~\cite{kim2024openvla}. Flow-matching policies
such as $\pi_0$/$\pi_{0.5}$~\cite{black2025pi0,black2025pi05} and
SmolVLA~\cite{shukor2025smolvla} run a separate action expert that attends to
the backbone's keys and values for 10 steps over a 50-action chunk. GR00T
N1~\cite{bjorck2025gr00t} and its successors use a DiT over action tokens that
cross-attends to backbone features; X-VLA~\cite{zheng2026xvla} adds
soft prompts per embodiment; VLA-Adapter~\cite{wang2026vlaadapter} predicts
the chunk in one pass through a bridge-attention head. The engine described here covers SmolVLA~\cite{shukor2025smolvla},
$\pi_{0.5}$~\cite{black2025pi05}, GR00T N1.7 (the successor of GR00T
N1~\cite{bjorck2025gr00t}), VLA-JEPA~\cite{sun2026vlajepa},
TurboVLA~\cite{xie2026turbovla}, VLA-Adapter~\cite{wang2026vlaadapter},
Xiaomi-Robotics-0~\cite{cai2026xr0} and -1~\cite{xiaomi2026xr1},
LingBot-VLA-V2~\cite{wu2026lingbotvla,wu2026lingbotvla2},
X-VLA~\cite{zheng2026xvla} and the world-action model
LingBot-VA~\cite{li2026lingbotva}; several build on
Qwen3-VL~\cite{qwen2025qwen3vl}. Whatever the head, a
call has the same shape: a prefix of a few hundred tokens processed once, and
an action head over 10--60 tokens, run once or a few times.

\paragraph{Inference runtimes.} TensorRT~\cite{tensorrt} and FlashRT~\cite{su2026flashrt}
reach tens of milliseconds for $\pi_{0.5}$ and GR00T N1.7 on a Jetson AGX Thor
with fused kernels, CUDA graphs and FP8/NVFP4 weights. FlashRT also has two
ROCm backends: one for CDNA data-center GPUs (MI300X, MI350X), and one for
RDNA GPUs, this chip's gfx1151 included, that runs $\pi_{0.5}$, GR00T N1.7
and LingBot-VLA-V2 in BF16 behind a PyTorch frontend.
vla.cpp~\cite{nguyen2026vlacpp} and Embodied.cpp~\cite{xu2026embodiedcpp} are
portable ggml-based C++ runtimes with CPU and GPU backends, including ROCm for
vla.cpp. LeRobot~\cite{cadene2026lerobot} runs several policies in PyTorch
with an optional \texttt{torch.compile}~\cite{ansel2024pytorch2}, and
Isaac-GR00T~\cite{isaacgr00t} is the reference code of GR00T N1.7.

\paragraph{Characterization.} VLA-HWBench~\cite{xu2026vlahwbench} measures
eighteen open VLAs on a Jetson AGX Thor and on the Ryzen AI Max+ PRO 395, the
chip of this work, with a seven-stage breakdown; Vishwanathan et
al.~\cite{vishwanathan2026characterizing} identify action generation as the
bottleneck on edge architectures. \vh{} takes the remedy VLA-HWBench calls
for, kernel fusion and low-bit weights for more models and platforms, to the
AMD APU, and we use its PyTorch measurements on the same chip as one baseline
(\S\ref{sec:eval}).

\section{Platform and workload}
\label{sec:platform}

The Ryzen AI Max+ 395 integrates a Radeon 8060S GPU (gfx1151, RDNA~3.5, 40
compute units, wave32, WMMA matrix instructions) with sixteen Zen~5 cores, an
XDNA~2 NPU that \vh{} does not use, and a 256-bit LPDDR5X-8000 memory system
shared by all of them~\cite{amd395}. Our test system is a GMKtec NucBox
EVO-X2 with 128\,GB of memory, 96\,GB of it assigned to the GPU. The chip's
configurable TDP spans 45--120\,W; this system runs near the top, and dense
GEMMs reach about 117\,W before the GPU clock drops from about 2.44 to
2.25\,GHz. All power figures in this report are package power as the amdgpu
driver reports it (PPT: CPU, GPU, NPU and memory controller), not wall power.
Table~\ref{tab:ceilings}
lists ceilings measured with a micro-benchmark shipped in the repository.
Two properties shape the engine. First, BF16, FP16 and INT8 WMMA run at the
same rate, about 48--50\,TFLOP/s (TOP/s for INT8), so INT8 saves bytes, not
compute. Second, DRAM bandwidth is about 240\,GB/s, behind a 32\,MB last-level
cache (MALL) at about 1\,TB/s.

\begin{table}[t]
\centering\small
\begin{tabular}{lrl}
\toprule
Ceiling & Measured & Note \\
\midrule
WMMA BF16$\to$FP32 & 48--50 TFLOP/s & $40\times512$ FLOP/clk at 2.4--2.5 GHz \\
WMMA IU8$\to$I32 & 49--51 TOP/s & same rate as BF16 \\
FP32 FMA (VALU) & 16.8 TFLOP/s & \\
DRAM read & 238--240 GB/s & LPDDR5X-8000, 256 bit (256 GB/s peak) \\
MALL, 4--32 MB working set & $\sim$1.04 TB/s & 32 MB Infinity Cache \\
L2, $\leq$1--2 MB & $\sim$4.3 TB/s & \\
\bottomrule
\end{tabular}
\caption{Measured ceilings of the Radeon 8060S (gfx1151), from
\texttt{bench/roofline/hw\_probe.hip}, at sustained clocks; at the 2.9\,GHz
peak clock the WMMA rate would be about 59\,TFLOP/s, in line with AMD's quoted
60\,TFLOPS FP16.}
\label{tab:ceilings}
\end{table}

A VLA call on this hardware is dominated by matrices with few rows. The
prefix has a few hundred rows (vision patches and prompt tokens); the action
head has 10--60. A GEMM with $T$ rows and a $K\times N$ weight performs
$2TKN$ operations on $2KN$ weight bytes, so at $T\leq 64$ it is
memory-bound by a wide margin (the ridge point is about 200 operations per
byte), and its time is the time to stream the weights once. Vendor GEMM
libraries are tuned for large $T$; at small $T$ their tiles leave most of the
GPU idle or re-read weights.

\section{Engine design}
\label{sec:engine}

\vh{} is written in C and HIP, without a framework. A model is loaded from a
GGUF file; \texttt{engine.c} dispatches on its architecture to one of the
model files, which share one set of kernels. Table~\ref{tab:models} lists the
models.

\begin{table}[t]
\centering\small
\setlength{\tabcolsep}{4pt}
\begin{tabular}{llccl}
\toprule
Model & Action generation & Views & Actions $\times$ steps & Gate reference \\
\midrule
SmolVLA & flow-matching expert, joint attn. & 2 & 50 $\times$ 10 & vla.cpp CPU \\
$\pi_{0.5}$ & flow-matching expert, joint attn. & 2 & 50 $\times$ 10 & vla.cpp CPU \\
GR00T N1.7 & DiT, cross-attn. to LM & 2 & 40 $\times$ 4 & vla.cpp CPU \\
VLA-JEPA & DiT, cross-attn. to LM & 2 & 7 $\times$ 4 & vla.cpp CPU \\
TurboVLA & ACT decoder, one pass & 2 & 12 $\times$ 1 & vla.cpp CPU \\
VLA-Adapter & bridge attention, one pass & 2 & 8 $\times$ 1 & vla.cpp CPU \\
Xiaomi-Robotics-0 & DiT over LM K/V (16 layers) & 2 & 30 $\times$ 5 & Embodied.cpp CPU \\
Xiaomi-Robotics-1 & DiT over LM K/V (36 layers) & 3 & 10 $\times$ 5 & PyTorch, CPU, f32 \\
LingBot-VLA-V2 & MoE expert (32 experts, top 4) & 3 & 50 $\times$ 10 & PyTorch, CPU, bf16 \\
X-VLA & soft-prompted DiT & 2 & 30 $\times$ 10 & Embodied.cpp CPU, f32 \\
LingBot-VA & video + action diffusion (WAM) & 2 & chunk-wise & PyTorch, CPU \\
\bottomrule
\end{tabular}
\caption{The models. Backbones range from DINOv3 + BERT (TurboVLA) to
Qwen3-VL-4B (Xiaomi-Robotics-0/1, LingBot-VLA-V2). All weights are open; the
GGUF files are published by vrfai or converted from the upstream checkpoints
with the converters named in the repository.}
\label{tab:models}
\end{table}

\paragraph{Residency.} All weights are uploaded once and packed into the
layouts the kernels read. The prefix runs once per call and its keys and values
stay on the GPU for the action head; no activation returns to the host between
denoising steps.

\paragraph{GEMMs for few rows.} The core is a family of BF16 WMMA GEMMs chosen
by the row count: a packed kernel for $T\leq64$ that streams the pre-packed
weight once with each wave computing a narrow column strip; a mid-size kernel
for 65--256 rows with K-chunking and K-start rotation to spread DRAM pages;
a wide-tile kernel for the vision towers; and a tiled kernel with LDS double
buffering for large prefixes. Bias, activations (GELU, GeGLU), RoPE,
residual adds and adaptive-norm modulation are fused into the epilogues where
a model needs them.

\paragraph{Attention.} Short-sequence attention uses FP16 WMMA with FP32
softmax accumulation: a flash-style kernel for the prefix, a kernel for the
action expert's joint attention over the cached prefix keys and values
($\pi_{0.5}$), cross-attention of DiT blocks to backbone layers, and FP16 WMMA
ViT attention where it passes the gate (VLA-JEPA, Xiaomi-Robotics-1).

\paragraph{Graphs and precision.} The whole call, including the denoising
loop, is captured in one HIP graph where the model allows it. BF16 is the
default; an opt-in W8A16 path stores the action head's GEMM weights as INT8
with one scale per output column and keeps activations in BF16.

\section{Correctness methodology}
\label{sec:correctness}

Actions are robot commands, so each change is checked before it is timed.
\begin{itemize}
\item \textbf{Numeric gate.} Each model has 8 input sets (2 for SmolVLA) of
  images, prompt, state and noise, and a reference chunk from an independent
  engine: vla.cpp's CPU engine, Embodied.cpp's CPU engine (f32 weights for
  X-VLA), or the checkpoint's own PyTorch policy on the CPU
  (Table~\ref{tab:models}). The bar is action cosine $\geq0.9999$ and
  $\max|\Delta|\leq3\cdot10^{-2}$ on the arm dimensions, in BF16 and in INT8,
  against the C++ references and Xiaomi-Robotics-1's PyTorch policy; X-VLA's
  is tighter (0.99999 and $10^{-2}$ in BF16, 0.99998 and $2\cdot10^{-2}$ in
  INT8). Gripper dimensions, which switch between two modes, are compared by
  sign ($\pi_{0.5}$, GR00T N1.7) or by side of 0.5 (VLA-JEPA). LingBot-VLA-V2
  is compared on all 14 joints against its PyTorch policy in bf16 with cosine
  $\geq0.999$ and $\max|\Delta|\leq0.3$ (INT8: 0.998 and 0.4), inside the
  spread between that policy's own bf16 and fp32 action experts (cosine
  0.994--0.999).
\item \textbf{Graph equals eager.} Graph replay and eager launch give
  bitwise identical outputs on every set.
\item \textbf{Bitwise regression.} A change claimed not to alter numerics
  must reproduce all 228 gate outputs of the previous build bit for bit
  (\texttt{tests/bitwise.sh}); v0.4.0 reproduced all 196 outputs of the
  release before it and added 32.
\item \textbf{Noise floor.} A change that does alter numerics is compared on
  LIBERO requests recorded from closed loops: its distance from the reference
  engine must stay below the distance between two noise seeds of the
  reference itself.
\end{itemize}

\section{Evaluation}
\label{sec:eval}

All measurements are on one Ryzen AI Max+ 395 with ROCm 7.2.1. Latencies are
from \texttt{bench/ab.sh}: each case runs three times in separate processes,
after the GPU has been idle for 15\,s, with 30 graph replays after warmup
($\pi_{0.5}$, which launches eagerly: 50 calls);
we report the median of the three p50 values. The \vh{} numbers come from one
session on the v0.4.0 build.

\begin{table}[t]
\centering\small
\setlength{\tabcolsep}{3.5pt}
\begin{tabular}{lrrrrrrrrr}
\toprule
& \multicolumn{2}{c}{\vh{}} & \multicolumn{2}{c}{CPU reference} &
\multicolumn{2}{c}{vla.cpp ROCm} & \multicolumn{2}{c}{PyTorch, this GPU} \\
\cmidrule(lr){2-3}\cmidrule(lr){4-5}\cmidrule(lr){6-7}\cmidrule(lr){8-9}
Model & BF16 & INT8 & ms & $\times$ & ms & $\times$ & ms & $\times$ \\
\midrule
SmolVLA & 46.9 & 44.8 & 511 & 10.9 & 378.5 & 8.1 & 78$^a$ & 1.7 \\
$\pi_{0.5}$ & 129.4 & 117.8 & 1586 & 12.2 & 375.9 & 2.9 & 442$^b$ & 3.4 \\
GR00T N1.7 & 69.3 & 53.8 & 548 & 7.9 & 210.1 & 3.0 & 258$^c$ & 3.7 \\
VLA-JEPA & 47.9 & 46.6 & 544 & 11.4 & 164.5 & 3.4 & -- & -- \\
TurboVLA & 11.0 & -- & 123 & 11.2 & 33.9 & 3.1 & -- & -- \\
VLA-Adapter & 63.8 & -- & 936 & 14.7 & 153.8 & 2.4 & 114$^b$ & 1.8 \\
Xiaomi-Robotics-0 & 84.6 & 78.0 & 1175$^d$ & 13.9 & -- & -- & -- & -- \\
Xiaomi-Robotics-1 & 135.8 & 121.4 & 3089$^e$ & 22.7 & -- & -- & -- & -- \\
LingBot-VLA-V2 & 358.0 & 306.4 & 2965$^f$ & 8.3 & -- & -- & -- & -- \\
X-VLA & 115.7 & 122.7 & 2121$^d$ & 18.3 & -- & -- & 206$^b$ & 1.8 \\
\bottomrule
\end{tabular}
\caption{Latency per call (ms) and speed-up of \vh{} BF16. CPU reference:
vla.cpp's CPU engine (16 threads) unless marked; $^d$Embodied.cpp's CPU
engine; $^e$the checkpoint's PyTorch policy in f32 on the CPU; $^f$in bf16.
PyTorch on this GPU (ROCm 7.2, PyTorch 2.14): $^a$LeRobot with
\texttt{torch.compile} max-autotune, measured here; $^b$VLA-HWBench's best
configuration on the same chip; $^c$Isaac-GR00T's compile recipe, with a
16-action chunk where \vh{} runs 40. LingBot-VA, a world-action model, takes
5.78\,s per predict with its cache full (5.34\,s INT8) against 41--45\,s for its
PyTorch reference on the CPU.}
\label{tab:latency}
\end{table}

\begin{figure}[t]
\centering
\includegraphics[width=\linewidth]{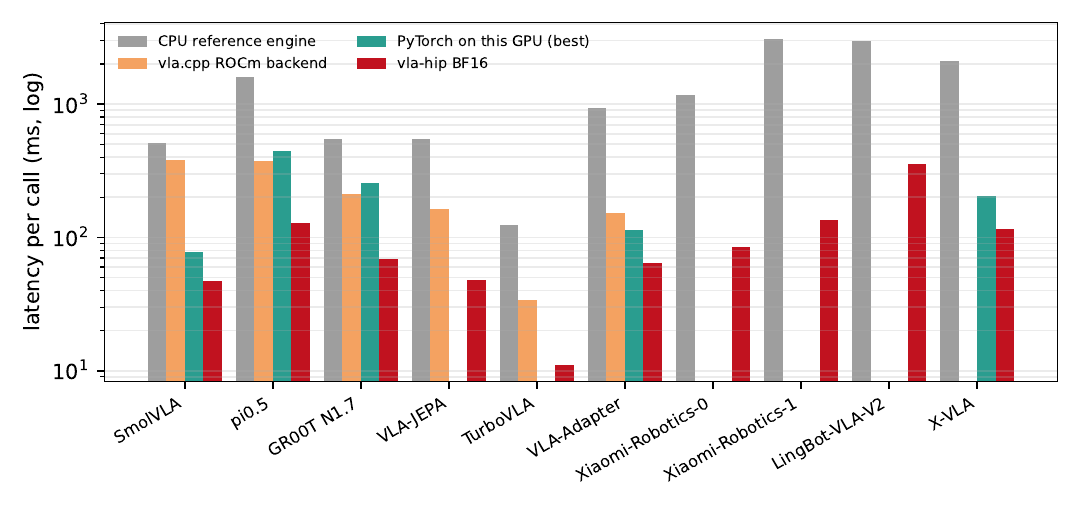}
\caption{Latency per call, log scale. Missing bars: no vla.cpp ROCm build for
the model, or no PyTorch measurement on this GPU.}
\label{fig:latency}
\end{figure}

\paragraph{Against other engines.} Table~\ref{tab:latency} and
Figure~\ref{fig:latency} compare \vh{} with three kinds of baseline. Against
the CPU reference engines it is 7.9--22.7$\times$ faster, and against
vla.cpp's own ROCm backend, which runs the same GGUF files through ggml's HIP
kernels, 2.4--8.1$\times$.

\paragraph{Against PyTorch on the same GPU.} To check that VLA-HWBench's PyTorch
numbers describe this machine, we ran its SmolVLA configuration (LeRobot
0.6.1, PyTorch 2.14.1+rocm7.2, \texttt{HuggingFaceVLA/smolvla\_libero}) here:
\texttt{torch.compile} max-autotune takes 78.2\,ms against VLA-HWBench's
77.7\,ms, reduce-overhead 117.4\,ms against 109\,ms, and eager 179.3\,ms
against 140\,ms. The compiled numbers, which are the ones we compare with,
agree within 1\%. \vh{} is 1.7$\times$ faster than compiled PyTorch for
SmolVLA, 1.8$\times$ for VLA-Adapter and X-VLA, 3.4$\times$ for $\pi_{0.5}$
and 3.7$\times$ for GR00T N1.7. The gains are largest for the models whose
PyTorch call is least captured by compilation: Isaac-GR00T compiles only the
action head, and LeRobot pads $\pi_{0.5}$'s prompt.

\paragraph{Across platforms.} For context, VLA-HWBench reports on a Jetson AGX
Thor: FlashRT runs $\pi_{0.5}$ at 72.8\,ms (FP16) and 44.4\,ms (NVFP4) for 10
actions, and GR00T N1.7 at 80.7\,ms (FP16) and 45.6\,ms (NVFP4) for 16 actions.
\vh{} runs $\pi_{0.5}$ with 10 actions at 124.2\,ms (111.5\,ms INT8) and GR00T
N1.7 with 40 actions at 69.3\,ms (53.8\,ms INT8) on the APU; the workloads
differ in prompt length and chunk size, so this is context, not a matched
comparison.

\begin{figure}[t]
\centering
\includegraphics[width=\linewidth]{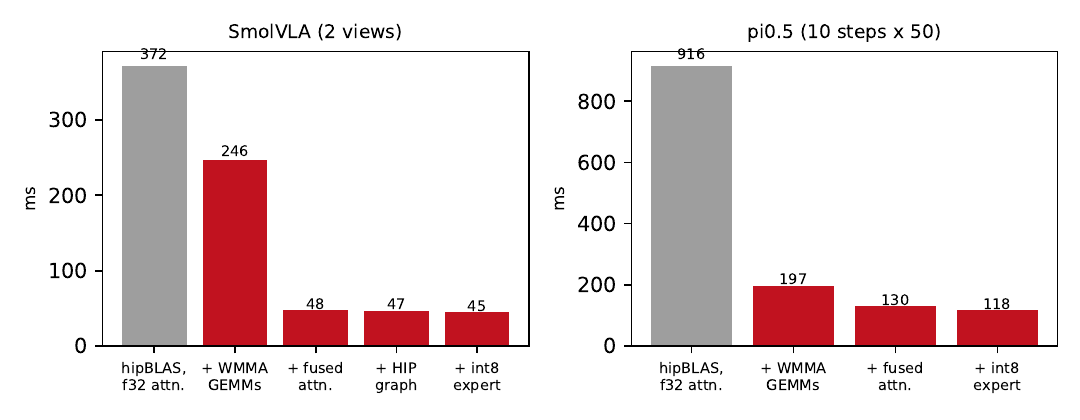}
\caption{Ablation ladder: each bar turns one optimization on, from the
reference paths the engine still carries (hipBLAS GEMMs and FP32 attention,
eager launch) to the default build. Median of three runs.}
\label{fig:ablation}
\end{figure}

\paragraph{Ablation.} Figure~\ref{fig:ablation} turns the optimizations on one
at a time, using the reference paths the engine keeps for checking. For
SmolVLA, replacing hipBLAS with the packed WMMA GEMMs takes the call from 372
to 246\,ms, fused FP16 attention to 47.7\,ms, the HIP graph to 47.0\,ms and
INT8 expert weights to 44.7\,ms: 8.3$\times$ in total. For $\pi_{0.5}$ the
GEMMs give 4.65$\times$ (916 to 197\,ms), attention 1.51$\times$ and INT8
1.11$\times$: 7.8$\times$ in total. For GR00T N1.7 the graph changes nothing
(69.8 to 69.5\,ms) and INT8 DiT weights save 22\% (54.1\,ms); for VLA-JEPA the
graph changes latency by 2\% and FP16 ViT attention saves 4\%. Graph capture,
the main gain of \texttt{torch.compile} in PyTorch (it cuts $\pi_{0.5}$'s
kernel launches from about 13{,}000 to 15~\cite{xu2026vlahwbench}), matters
little here because the engine issues few, large kernels; the time is in the
kernels themselves.

\begin{figure}[t]
\centering
\includegraphics[width=\linewidth]{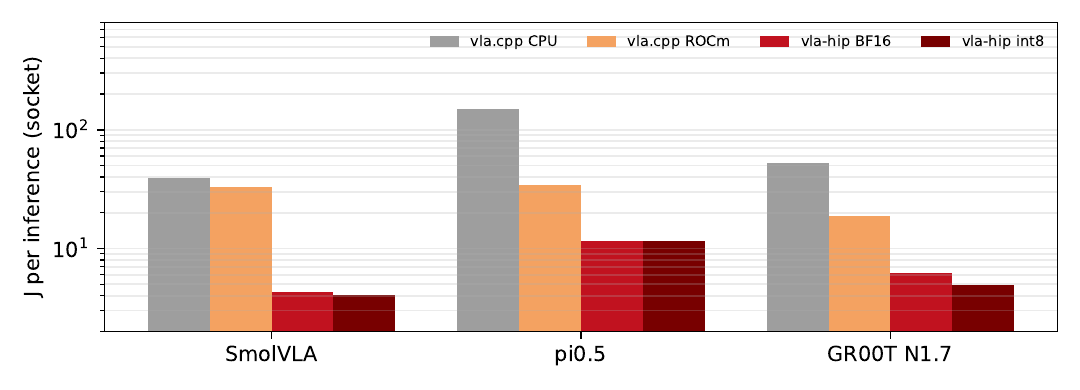}
\caption{Energy per inference from the APU's package power (amdgpu PPT: CPU,
GPU, NPU and memory controller; not DRAM or the rest of the system), log
scale.}
\label{fig:energy}
\end{figure}

\paragraph{Energy.} The APU's package power, sampled every 100\,ms while an
engine runs continuously, averages 85--93\,W whichever engine runs, and nears
the 120\,W limit only during dense prefixes, so energy per inference follows
latency (Figure~\ref{fig:energy}): SmolVLA takes 4.3\,J
on \vh{} against 39.5\,J on vla.cpp's CPU engine and 32.7\,J on its ROCm
backend; $\pi_{0.5}$ 11.5\,J against 148.3\,J and 34.2\,J; GR00T N1.7 6.2\,J
(5.0\,J INT8) against 52.0\,J and 18.6\,J. Idle power is about 9\,W.
\vh{} also leaves the CPU almost free: it keeps two cores busy while
predicting by default and one with blocking synchronization, where vla.cpp's
CPU engine fills all sixteen.

\paragraph{Where the time goes.} Per-operator rooflines built from each model's
GEMM and attention shapes (\texttt{bench/roofline/roofline.py}) give floors
of 61--72\% of the measured time end to end for the models analysed in detail
(e.g.\ $\pi_{0.5}$ 130.0\,ms against an 87\,ms floor, SmolVLA 46.8 against
32, GR00T N1.7 69.0 against 50, LingBot-VLA-V2 356.6 against 217.7). The
denoising steps are memory-bound, which is why INT8 weights help the action
heads; the dense prefix of $\pi_{0.5}$ is compute-bound and runs at the package
power limit.
INT8 does not always help: X-VLA's DiT runs 262 rows, where its GEMMs are no
longer memory-bound, and the byte-to-BF16 conversion costs more than halving
the weight bytes saves (122.7 against 115.7\,ms).

\section{Closed loop}
\label{sec:closedloop}

Speed is useful only if the policy still succeeds. Table~\ref{tab:libero}
summarizes LIBERO~\cite{liu2023libero} with vla.cpp's client and settings,
200 episodes per suite, \vh{} averaged over two noise seeds where the model
takes noise, next to vla.cpp's (or Embodied.cpp's) CPU engine through the same
client and server.

\begin{table}[t]
\centering\small
\setlength{\tabcolsep}{4pt}
\begin{tabular}{lrrrr}
\toprule
Model & \vh{} BF16 & \vh{} INT8 & CPU engine, same harness & Suites \\
\midrule
GR00T N1.7 & 93.2 & 94.1 & 94.3 & 4 \\
$\pi_{0.5}$ & 72.8 & 72.6 & 71.9 & 4 \\
SmolVLA & 67.4 & 67.9 & 66.8 & 4 \\
VLA-JEPA & 98.1 & 98.4 & 97.6 & 4 \\
TurboVLA & 97.3 & -- & 97.6 & 4 \\
VLA-Adapter & 97.1 & -- & 96.3 & 4 \\
Xiaomi-Robotics-0 & 97.9 & 97.3 & 97.9 & 4 \\
X-VLA & 97.3 & 96.9 & 96.8 & 4 \\
LingBot-VA & 97.3 & 95.5 & -- & LIBERO-10 \\
\bottomrule
\end{tabular}
\caption{LIBERO success (\%), mean over the suites run. The CPU engine is
vla.cpp's, Embodied.cpp's for Xiaomi-Robotics-0 and X-VLA; LingBot-VA has no
C++ engine. Per-suite numbers are in the repository's README.}
\label{tab:libero}
\end{table}

Across the eight VLA models the mean success of \vh{} BF16 lies within
1.1 points of the CPU engine's in the same harness, and INT8 within 1.0
point of BF16, inside the run-to-run spread of 200-episode suites. Beyond
LIBERO, Xiaomi-Robotics-1 runs RoboCasa~\cite{nasiriany2024robocasa} through Xiaomi's own evaluation
client; LingBot-VLA-V2's RoboTwin~2.0~\cite{chen2025robotwin2} checkpoint succeeds on 10 of 10 seeds
of \texttt{beat\_block\_hammer}, on raw renders and on renders denoised by
OIDN~\cite{oidn} on the GPU. The GEAR-SONIC whole-body stack is measured as a
system in \S\ref{sec:sonic}.

\begin{figure}[htbp]
\centering
\includegraphics[width=\linewidth]{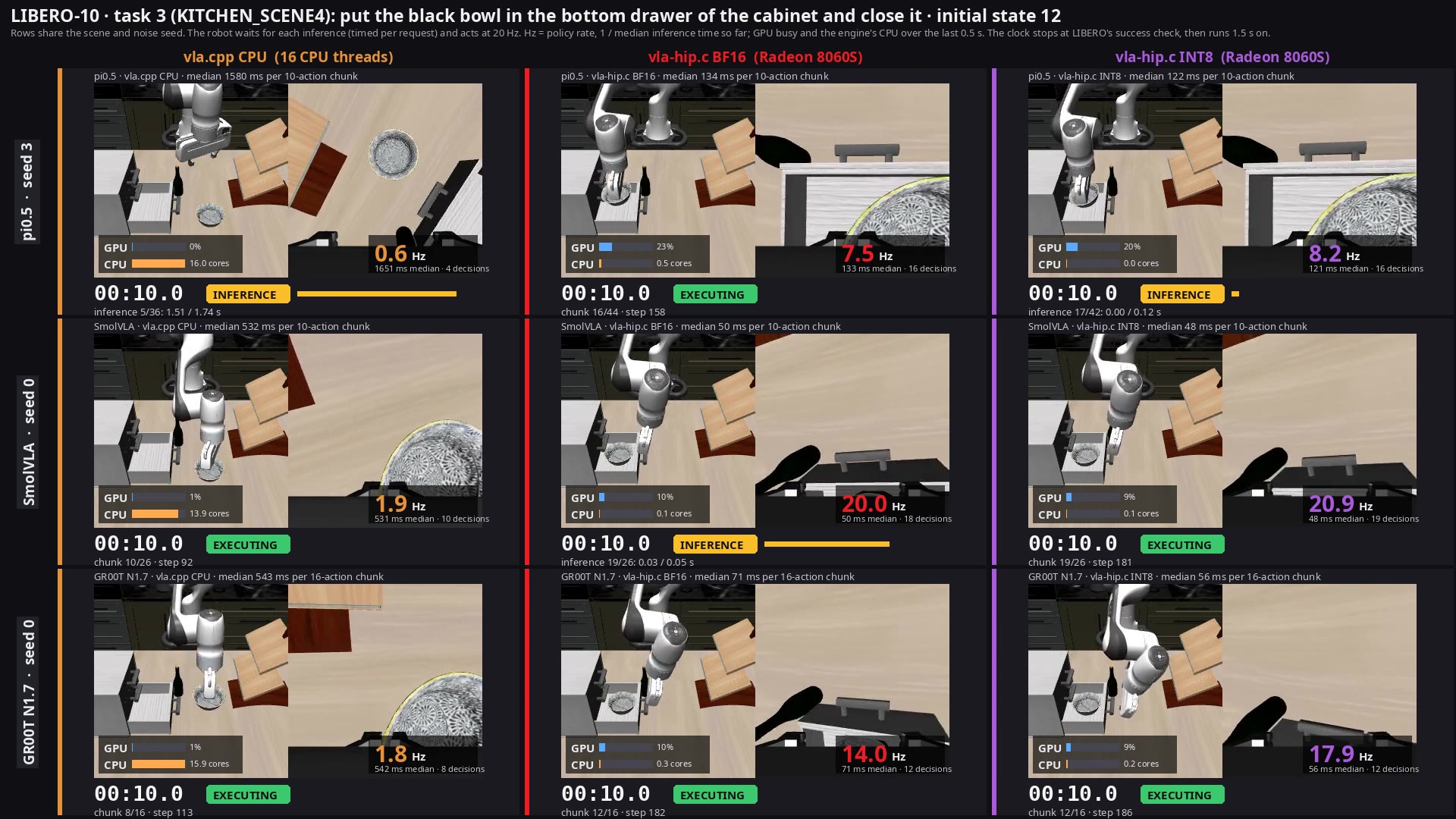}
\caption{LIBERO-10 task~3 on one Ryzen AI Max+ 395, ten seconds in. Rows:
$\pi_{0.5}$, SmolVLA, GR00T N1.7; columns: vla.cpp's CPU engine, \vh{} BF16,
\vh{} INT8. Each panel shows the engine's policy rate (Hz), GPU and CPU use;
the robot waits for every inference and acts at 20\,Hz.}
\label{fig:libero_grid}
\end{figure}

\paragraph{Against the clock.} When the simulated robot waits for every
inference and acts at 20\,Hz, the policy rate is the inverse of the latency:
$\pi_{0.5}$ runs at 0.6\,Hz on vla.cpp's CPU engine and 7.5\,Hz on \vh{} (recorded on the v0.3.1 engine),
SmolVLA at 1.9 against 20\,Hz, GR00T N1.7 at 1.8 against 14\,Hz. On LIBERO-10
scenes \vh{} reaches LIBERO's success check 1.5--3.2$\times$ sooner in wall
time ($\pi_{0.5}$: 14--26\,s against 46--69\,s). Figure~\ref{fig:libero_grid}
is one frame of that comparison; the videos are on the project page.

\FloatBarrier
\section{System case study: GR00T N1.7 + GEAR-SONIC}
\label{sec:sonic}

The tables above measure one policy call. A humanoid whole-body stack also
asks whether that call still fits next to a high-rate controller on the same
package. This section is that system case: GR00T N1.7 as the VLA, NVIDIA's
GEAR-SONIC~\cite{luo2026sonic} as the whole-body controller, and a simulated
Unitree G1 as the plant, all on one Ryzen AI Max+ 395.

\begin{figure}[htbp]
\centering
\includegraphics[width=\linewidth]{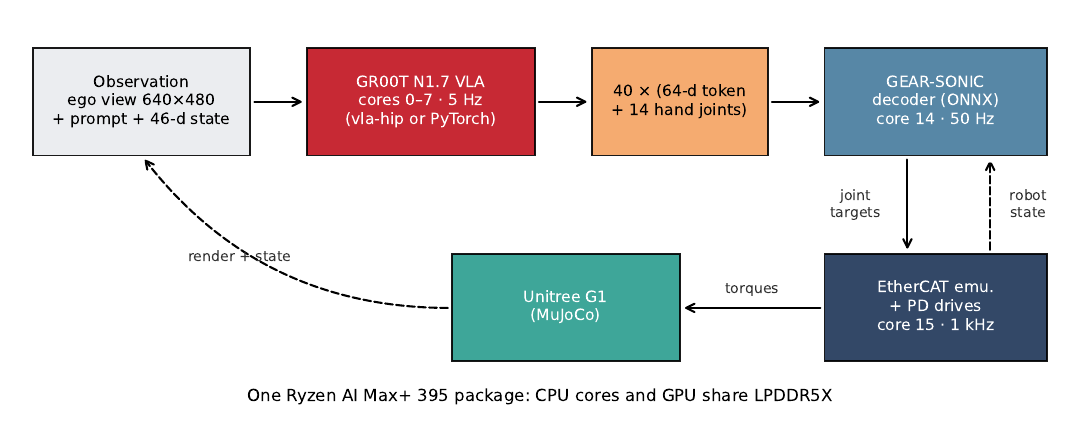}
\caption{GEAR-SONIC deployment on one APU. The VLA's motion tokens feed the
decoder, whose 29 joint targets go to an emulated EtherCAT bus with PD drives
that moves the G1 (the upstream stack sends them over DDS at 500\,Hz);
dashed arrows are feedback (the rendered view and state back to the VLA, the
robot state back to the decoder). Each stage runs at its own rate on its own
cores, sharing LPDDR5X.}
\label{fig:sonic_stack}
\end{figure}

\paragraph{Architecture and deployment.} Figure~\ref{fig:sonic_stack} is the
data path. A single 640$\times$480 ego view, a language prompt and 46-d
proprioception enter a G1-tuned GR00T N1.7 checkpoint
(\texttt{wsagi/GR00T-N1.7-G1-SONIC-BonesSeed-V2}). As in NVIDIA's
GR00T-WholeBodyControl stack~\cite{gr00twbc}, the VLA replaces SONIC's
planner and encoder: each step of its 40-step chunk has 78 dimensions, a 64-d
motion token that fills the decoder's \texttt{token\_state} input and 14 hand
joints. The decoder takes the token with ten frames of proprioception
(base angular velocity, joint positions and velocities, last actions and
gravity direction) and produces 29 joint targets, which a bus and PD loop
applies to the G1. The upstream stack runs the VLA at 2.5\,Hz and publishes
motor commands to the robot's drives at 500\,Hz over DDS; here the VLA runs
at 5\,Hz (a 200\,ms period) on cores~0--7, the decoder at 50\,Hz on
core~14, and core~15 emulates a 1\,kHz EtherCAT master with position-mode
drives, stepping MuJoCo at 2\,kHz. We convert the checkpoint to GGUF, gate
it against vla.cpp's CPU engine, and run the stack from the upstream
decoder, MJCF and gains (\texttt{bench/gr00t\_sonic\_loop.py}), without a
real-time kernel.
Isaac-GR00T's policy-server clients can drive the same GGUF through
\texttt{python/vla\_hip\_gr00t\_server.py}. The PyTorch ROCm numbers in this
section are a matched baseline on the same chip, checkpoint and rate/core
map; scripts and logs are in \texttt{docs/gr00t-sonic.md}.

\begin{figure}[htbp]
\centering
\includegraphics[width=\linewidth]{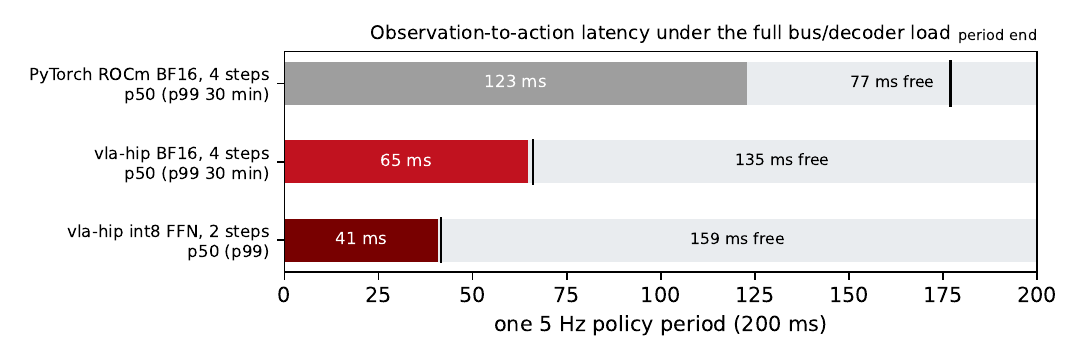}
\caption{One 5\,Hz policy period (200\,ms). Coloured width is
observation-to-action p50 under the full bus/decoder load; the black tick is
p99 over a 30-minute run where measured. Remaining grey is headroom.}
\label{fig:sonic_headroom}
\end{figure}

\FloatBarrier
\begin{table}[htbp]
\centering\small
\captionsetup{justification=centering}
\setlength{\tabcolsep}{4pt}
\begin{tabular}{lrrrr}
\toprule
Configuration & PyTorch ROCm & \vh{}, full load & $\times$ & Headroom at 5\,Hz \\
\midrule
BF16, 4 steps, idle GPU p50 & 123 & 61.4$^a$ / 62.4$^b$ & 2.0 & -- \\
BF16, 4 steps, 5\,Hz closed loop & 123 (124) & 64.6 (65.6) & 1.9 & 135\,ms of 200\,ms \\
\quad 30\,min at 5\,Hz, p50 (p99) & 123 (177) & 64.7 (66.0) & 1.9 / 2.7 & 135\,ms \\
int8 DiT FFN, 2 steps, idle & 81 & 38.0$^a$ & 2.1 & -- \\
int8 DiT FFN, 2 steps, 5\,Hz & 81 (118) & 40.9 (41.6) & 2.0 & 159\,ms \\
\bottomrule
\end{tabular}
\caption{GEAR-SONIC observation-to-action latency (ms), p50 (p99).
PyTorch ROCm is the matched baseline on this chip; \vh{} is measured next to
the full load (bus + decoder + EGL render) unless marked.
$^a$engine only (\texttt{vla\_hip\_predict});
$^b$observation to action back to back.
Headroom is the 200\,ms policy period minus p50.}
\label{tab:sonic}
\end{table}

\paragraph{Latency under the full stack.} Figure~\ref{fig:sonic_headroom} and
Table~\ref{tab:sonic} put the VLA next to the bus and decoder at 5\,Hz.
\vh{} BF16 with four flow steps takes 64.6\,ms p50 observation to action
(65.6\,ms p99) against 123\,ms (124\,ms) for PyTorch ROCm: about half the
call, and 135\,ms of spare time in the 200\,ms period where PyTorch keeps
about 77\,ms. The optional configuration (int8 DiT FFN weights, two flow
steps) is 40.9\,ms against 81\,ms. Rendering the ego view on the GPU just
before each call wakes the GPU and \emph{cuts} engine time by about 2\,ms
relative to a paced idle call; the bus and decoder then add only
0.5--0.8\,ms, so the shared LPDDR5X and package power budget absorb the
control stack without erasing the gain.

\paragraph{Stability and resource partition.} Over a 30-minute acceptance
run at 5\,Hz (9{,}000 calls under the full load), \vh{}'s p50 stays at
64.7\,ms and its p99 at 66.0\,ms, 1.3\,ms above the p50, while the PyTorch
ROCm p99 rises to 177\,ms. The decoder never misses a 20\,ms tick
(p99.9 $\leq$1.93\,ms); bus work stays under 260\,\textmu{}s at p99.9.
Pinning the VLA to cores~0--7 does not change its latency, and the engine
itself keeps only one or two cores busy while predicting
(\S\ref{sec:eval}): the rest of the package stays available for the 1\,kHz
bus and the decoder. That is the system reading of the energy result: on an
APU whose CPU and GPU share one power budget and one memory system, a faster
VLA is also the configuration that leaves
bandwidth and cores for the controller that actually moves the robot.

\paragraph{Accuracy.} Open-loop motion-token MSE on 270 held-out frames is
0.00242 / 0.00269 for two noise seeds (71.4\% / 70.9\% of tokens on the
recorded 1/16 FSQ grid), matching a $\sim$0.0022--0.0027 / $\sim$71\% band
reported for the same checkpoint under PyTorch; int8 DiT weights do not move
those digits. The timed runs above hold the pelvis with an elastic band, so
that every configuration sees the same load.

\begin{figure}[htbp]
\centering
\includegraphics[width=\linewidth]{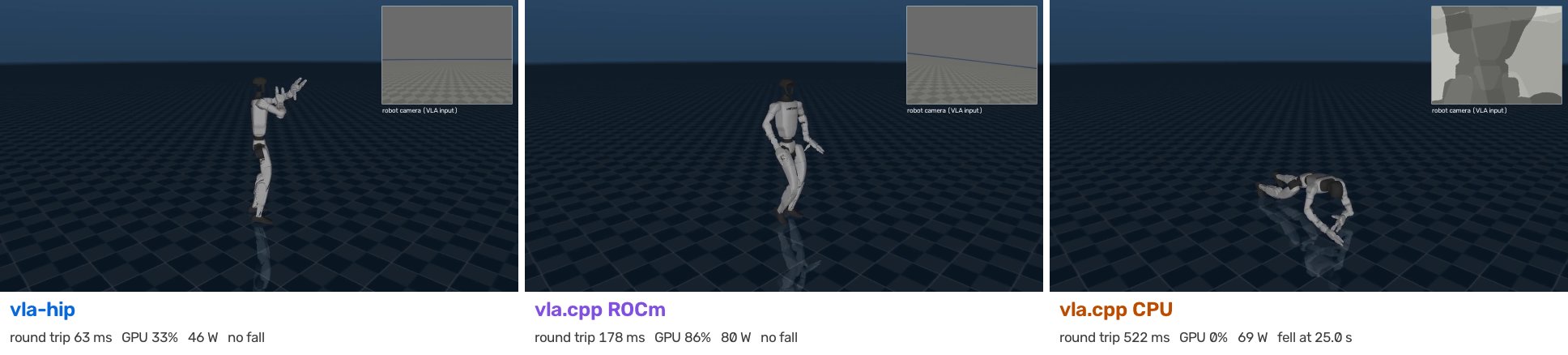}
\caption{The G1 under GEAR-SONIC with the pelvis released, the same 40\,s
script on three engines behind the same policy server (one session; the
inset is the VLA's camera). In this session the CPU engine's G1 fell at
25.0\,s. Videos on the project page.}
\label{fig:g1_engines}
\end{figure}

\paragraph{Free whole-body motion.} A separate demonstration releases the
robot. The VLA process becomes an Isaac-GR00T policy client that sends
\texttt{get\_action} to \vh{}'s policy server every 0.2\,s; after a 2\,s
hold, the G1 follows a 40\,s instruction script (stand, squat, forward
lunge, walk and turn around) on GEAR-SONIC's decoder alone. The same loop
runs with vla.cpp's ROCm backend and its CPU engine (8 threads on the VLA
cores) behind the same server (Figure~\ref{fig:g1_engines}). Over three
sessions, \vh{} answers in 63.6\,ms p50 at 32.5\% GPU busy and 49\,W package
power, vla.cpp ROCm in 177\,ms at 85\% and 80\,W, and the CPU engine in
379--527\,ms, slow enough that the decoder runs past the end of the 40-step
plan on 33--66\% of its ticks. Over every recorded run of the script, the
G1 fell in 0 of 8 runs on \vh{}, 1 of 4 on vla.cpp ROCm and 2 of 4 on the
CPU engine. The faster engine thus keeps the plan fresh, and does so in a
third of the GPU and 31\,W less than vla.cpp's ROCm backend.

\paragraph{The CPU half of the APU.} The whole-body controller never
touches the GPU. GEAR-SONIC's decoder (the release model, about 10\,M
parameters) runs on one Zen~5 core with ONNX Runtime's CPU backend and a
single thread~\cite{onnxruntime}. In one free-motion session on \vh{} it takes
0.89\,ms p50 and 1.86\,ms p99.9 per 20\,ms tick (0 of 2{,}001 ticks late),
and the controller process, including observation building, keeps core~14
5.7\% busy (median; 8.1\% p95); over the thirty-minute run, p99.9 is
1.93\,ms and no tick of 90{,}005 is late. For scale, SONIC's authors report
1--2\,ms per policy forward pass on a Jetson Orin GPU with TensorRT and CUDA
graphs for their largest, 42\,M-parameter model~\cite{luo2026sonic}; the
models, hardware and timers differ, so this is context rather than a matched
comparison. What the CPU placement buys on an APU is isolation: the GPU stays
free for the VLA, and the controller's timing depends on the VLA only through
shared memory bandwidth. That dependence is visible: next to vla.cpp's ROCm
backend, which keeps the GPU 85\% busy, the same decoder on the same core
takes 1.44\,ms p50 (2.17\,ms p99.9) and its process 7.7\% of the core, against
0.89\,ms and 5.7\% next to \vh{}. A faster VLA thus also leaves more memory
bandwidth for the controller.

\section{Lessons}

\begin{itemize}
\item \textbf{Shape the GEMM to the row count.} The largest single gains in
  the ablation come from GEMMs that stream each weight once at 10--300 rows,
  not from graph capture or fusion of elementwise operations.
\item \textbf{INT8 pays where the call is memory-bound.} With BF16 and INT8
  WMMA at the same rate, INT8 weights help the action heads (up to 22\% for
  GR00T N1.7) and hurt where a GEMM has hundreds of rows (X-VLA).
\item \textbf{Let the gates decide defaults.} Faster variants that change
  numerics stay opt-in until they pass the gate and the noise-floor check:
  FP16 ViT attention is the default for VLA-JEPA after that check and stays
  opt-in for GR00T N1.7.
\item \textbf{Power follows time.} Every engine draws a similar 85--93\,W of
  package power on average, so on this chip faster also means less energy;
  only dense prefixes reach the power limit.
\item \textbf{System headroom matters as much as the microbenchmark.} On the
  GEAR-SONIC stack the same kernels that cut the call in half also keep
  p99 flat for thirty minutes and leave the 1\,kHz / 50\,Hz control path
  its cores; a 123\,ms PyTorch call on a 200\,ms period does not.
\item \textbf{Use both halves of the APU.} The GPU runs the VLA and one
  CPU core runs the 50\,Hz whole-body controller in under 2\,ms at p99.9,
  another the 1\,kHz bus; the controller needs no GPU time, and only the
  shared memory system couples it to the VLA.
\end{itemize}

\section{Limitations}

\vh{} has been built and tested on one ISA (gfx1151); CDNA ports are
planned but not done. All measurements use a system configured near the top
of the chip's 45--120\,W cTDP range, where package power averages 85--93\,W
during inference; the Ryzen AI Embedded X199 runs the same chip at 45--55\,W,
where compute-bound stages such as dense prefixes and vision towers will
slow down more than the memory-bound denoising steps. Measurements on X199
hardware are left to a later version of this report. All closed loops are in
simulation. The PyTorch
baselines on this GPU are VLA-HWBench's except SmolVLA, which we re-measured,
and some of their workloads differ from \vh{}'s (GR00T N1.7's chunk, $\pi_{0.5}$'s
prompt). The RoboTwin evaluation covers one task, and its denoised renders use
the colour image only. LingBot-VA's and LingBot-VLA-V2's references are PyTorch
policies on the CPU, with no second C++ implementation. The GEAR-SONIC comparison uses a matched PyTorch ROCm baseline on this chip
and a loop rebuilt from public parts, without a real-time kernel. Its timed
runs hold the pelvis; the free-motion demonstration counts falls over a
handful of runs per engine, which shows a trend, not a success rate.

\section{Availability}

Code, gates, input sets, measurement scripts and the logs behind every number
in this report: \url{https://github.com/rocPAI-Forge/vla-hip} (Apache License
2.0), release v0.4.1, whose engine and outputs are those of v0.4.0. The GGUF files are vrfai's or converted from the
upstream checkpoints with the converters in the repository. Videos of the
LIBERO comparison, the G1 demonstration and RoboTwin are on the project
page, \url{https://rocpai-forge.github.io/vla-hip/}.

\section*{Acknowledgments}
This work builds on vla.cpp and Embodied.cpp, whose CPU engines serve as
references, and on the open checkpoints of the model authors. The code was
developed, and this report drafted, with AI coding assistants; the authors
checked all code, data and text.

\bibliographystyle{unsrt}
\bibliography{refs}
\end{document}